\documentclass[pdflatex,sn-basic,Numbered,iicol]{sn-jnl}

\usepackage{graphicx}
\usepackage{amsmath,amssymb}
\usepackage{booktabs}
\usepackage{adjustbox}
\usepackage{textcomp}
\usepackage{url}

\begin{document}

\title[LLM-free entity graphs for multi-hop retrieval]{Title Anchors Help, Tested Co-occurrence Edges Do Not: A Component Analysis of LLM-Free Entity Graphs on Wikipedia Multi-Hop Benchmarks}

\author*[1]{\fnm{Yawar} \sur{Azad}}\email{yawar@gcetj.ac.in}

\affil*[1]{\orgdiv{Department of Computer Engineering}, \orgname{Government College of Engineering and Technology}, \orgaddress{\city{Jammu}, \postcode{181122}, \state{Jammu and Kashmir}, \country{India}}}

\abstract{\textbf{Purpose:} Graph-based retrieval for multi-hop question answering often builds entity graphs with large language models (LLMs). We ask which components of an LLM-free passage--entity graph, built from named-entity mentions and walked with personalized PageRank from dense seeds, improve retrieval.

\textbf{Methods:} We tested topic-conditioned co-occurrence nulls for edge selection in simplified all-null synthetic corpora at a nominal false-discovery rate (FDR) of 0.10. After tuning on 3,000 previously evaluated questions, we fixed the configuration, recorded its cryptographic hash and ran it once on 3,000 new questions from the 2WikiMultiHopQA, HotpotQA and MuSiQue development splits. A transfer test used MultiHop-RAG news, whose passages are not titled by entities.

\textbf{Results:} The nulls failed to control the FDR when plugged in (0.33), when the number of topics was misspecified (0.18--0.22) and when documents were duplicated (0.95). The walk raised macro Recall@5 from 70.3 to 80.4 (+10.08 points, 95\% CI [9.23, 10.92]), with gains on every dataset; a dense--BM25 hybrid and LinearRAG, run afterwards, both trailed it. Title anchoring, which links an entity mention to the passage titled by that entity, added 4.27 points, whereas entity--entity edges changed Recall@5 by a negligible \textminus{}0.16 points. With a 7B open reader, exact match rose from 34.2 to 40.6. On news, the walk changed Recall@5 by \textminus{}3.32 points and BM25 was strongest.

\textbf{Conclusion:} LLM-free entity walks help on entity-titled corpora, through both the walk and title anchors, but are not a general addition to dense retrieval.}


\maketitle

\section{Introduction}\label{sec:introduction}

Multi-hop questions need evidence that is not similar to the question~\cite{src_3ef60f4b9e,src_b895a5852b}. In ``Where was the director of film X born?'', the second passage is about the director, and the question never names that person~\cite{src_9fc8cca664}. Dense retrievers find the first hop and often miss the second~\cite{src_8b9254a475,src_9697687359}. Graph-based retrieval-augmented generation (GraphRAG) addresses this by walking from retrieved evidence to related passages through an entity graph~\cite{src_8d5d5529d1,src_9697687359,src_83ddede3d4}.

Most strong GraphRAG systems build that graph with a large language model that extracts triples or summaries~\cite{src_8d5d5529d1,src_9697687359,src_b656b3a169}. Indexing then costs tokens for every passage and inherits extraction errors~\cite{src_f3d5b538a4,src_42f97b956f}. A second line of work avoids relation extraction~\cite{src_f3d5b538a4,src_366d3a7cb6}. It builds graphs from lightweight entity mentions, sentence links, co-occurrence statistics or embedding geometry and propagates relevance with personalized PageRank (PPR)~\cite{src_f3d5b538a4,src_42f97b956f,src_8a388fb262,src_9a94aea40a,src_647a26e5a7}. These systems change several components at once, so the contribution of each component is hard to isolate.

This paper isolates components under one dense-seeded walk. It began as a study of a specific edge signal: entity pairs that co-occur more often than their passages' topics predict. If such a topic-conditioned null were calibrated, edges could be selected with false-discovery control~\cite{src_fd901defbf}, in the spirit of statistically validated co-occurrence networks~\cite{src_80c9374cdf}. In our synthetic tests the null was not calibrated (empirical FDR 0.328 at a nominal 0.10 for the plug-in null), and as a ranking it did not improve retrieval (\textminus{}0.16 Recall@5 points). On these corpora, the components that helped turned out to be simpler.

The paper does not propose a new retrieval architecture: dense seeding, NER-based entity graphs and PPR all appear in prior systems~\cite{src_9697687359,src_42f97b956f,src_f3d5b538a4}. Its contributions are controlled evidence about which of these components carry the gain:
\begin{itemize}
  \item A synthetic calibration study of topic-conditioned co-occurrence nulls for edge selection, limited to simplified simulators. At a nominal FDR of 0.10, the empirical rate clearly exceeds the nominal level for the plug-in null (0.328), for fitted LDA with a misspecified number of topics (0.180--0.220) and for duplicated units (0.950, where an oracle null also fails at 0.890). With the correct number of topics the fitted-LDA estimate (0.150, 95\% CI 0.09--0.23) is inconclusive. With independent units, the oracle null (0.037) and a conditional test given known discrete topic strata (0.025) both control the rate conservatively, but neither is available when topics must be inferred.
  \item A pre-registered, single-run evaluation on 3,000 held-out questions from three official development splits~\cite{src_9fc8cca664,src_3ef60f4b9e,src_b895a5852b}, tuned only on the previously evaluated HippoRAG-release subsets~\cite{src_8d5d5529d1}. The dense-seeded walk improves macro Recall@5 over BGE-base dense retrieval by 10.08 points [9.23, 10.92], and in a secondary comparison added after the pre-registered test it also exceeds LinearRAG run from its released code~\cite{src_f3d5b538a4}.
  \item A component analysis. Title anchoring, an exact-title link from an entity mention to the passage it names, contributes 4.27 points [3.76, 4.78]. Co-occurrence edges of four kinds do not improve the walk, and topic-residual edges reduce Recall@5 by a negligible \textminus{}0.16 points. This suggests that LLM-free graph designs should prioritize mention-to-passage anchoring over pairwise entity statistics, at least on entity-titled corpora.
  \item A pre-registered transfer test on a corpus without entity titles. On 2,255 MultiHop-RAG questions over news articles~\cite{src_abbace2007}, with the configuration unchanged, the walk changes Recall@5 by \textminus{}3.32 points relative to dense retrieval, and in exploratory runs it also falls below BM25 and the dense--BM25 hybrid when seeded from them. This bounds the claims above to entity-titled corpora.
\end{itemize}

\section{Related Work}\label{sec:related}
\subsection{LLM-indexed graph retrieval}

HippoRAG builds a knowledge graph with LLM open information extraction and ranks passages by PPR from query entities~\cite{src_8d5d5529d1}. HippoRAG 2 adds dense passage nodes and query-to-triple matching and reports strong multi-hop recall with a 7B embedder and a 70B LLM~\cite{src_9697687359}. LightRAG, NodeRAG, RAPTOR and related systems use LLM-written summaries or heterogeneous nodes~\cite{src_b656b3a169,src_43f24d6614,src_8bd3cc4fa0}. Systematic comparisons find that graph retrieval helps mainly on multi-hop questions, while dense or hybrid retrieval stays strong on single-hop ones~\cite{src_4fff969fd7,src_e1dd50f882}. Our method uses no LLM at indexing or retrieval, so we treat these systems as context, not as matched baselines.
\subsection{Relation-free, extraction-free and co-occurrence graphs}

LinearRAG builds a relation-free tri-graph of entities, sentences and passages with lightweight entity extraction and semantic linking~\cite{src_f3d5b538a4}. NexusRAG adds a corpus-level entity neighbourhood from joint co-occurrence and semantic similarity~\cite{src_8a388fb262}. SPRIG replaces LLM graph building with NER co-occurrence graphs and PPR on CPU~\cite{src_42f97b956f}. ContextRAG builds a hierarchical graph from embedding geometry without extraction~\cite{src_647a26e5a7}, and SAG2 retrieves multi-hop evidence with BM25 and decision models and no embeddings~\cite{src_0be58c8559}. BRIDGE walks an inter-document reference graph with PPR and reranks with a cross-encoder~\cite{src_9a94aea40a}. SlimRAG drops the graph and selects context through an entity-to-chunk table~\cite{src_366d3a7cb6}. Two public 2026 repositories are close to our design: hopscope (github.com/sushmit-gujar/hopscope, commit f6abd67, 23 October 2026) seeds PPR with dense scores and query entities over a regex entity graph in which each passage links to its own title entity with weight 2, and HopGraph (github.com/kanika190905/HopGraph, commit 98d4d39, 25 October 2026) fuses spaCy-entity PPR with a BM25--dense hybrid on MuSiQue. Relative to these systems, our study separates three ingredients that they combine (dense seeding, title anchoring and entity--entity edges) and measures each under one pre-registered protocol on three benchmarks. SPRIG is the closest pipeline precedent, combining NER co-occurrence graphs with PPR~\cite{src_42f97b956f}; we did not run it. We do run LinearRAG, a published relation-free graph retriever with released code, on identical questions, and we add negative evidence on co-occurrence edges and their calibration.
\subsection{Statistical validation of co-occurrence}

Statistically validated networks keep only co-occurrence links that a null model rejects, and they have been used for topic modelling and document clustering~\cite{src_80c9374cdf}. Our calibration study asks the same question for entity graphs built for retrieval, with topic-conditioned nulls estimated from the corpus. Benjamini--Hochberg control of the false-discovery rate is guaranteed for independent p-values~\cite{src_fd901defbf} and also under positive regression dependence among them~\cite{src_8e2dd93326}, so dependence between pairwise test statistics does not by itself invalidate it. A different problem arises when the units the null is computed over are not independent: the p-values themselves are then wrong.
\subsection{Hyperlink-based multi-hop retrieval}

Before GraphRAG, multi-hop retrievers over Wikipedia followed real hyperlinks~\cite{src_b0b8ddcd1c,src_381c2c9bac}. PathRetriever learns to walk hyperlinked reasoning paths~\cite{src_b0b8ddcd1c}, and HopRetriever represents hops through hyperlink mentions~\cite{src_381c2c9bac}. Multi-hop dense retrieval avoids explicit graphs and notes that hyperlink-based methods may not transfer where links are scarce~\cite{src_8b9254a475}. Title anchoring approximates a subset of such links from plain text, using only NER output and passage titles. An exact title match is not a verified hyperlink, and it can link the wrong page when titles collide. The same scope limit applies: it needs entity-titled passages~\cite{src_8b9254a475}.

\section{Can Topic-Conditioned Co-occurrence Be Calibrated?}\label{sec:calibration}

The study first asked whether entity edges could be selected by a hypothesis test. For an entity pair $(a, b)$ with $c_{ab}$ co-occurring units, a topic-conditioned null gives the expected count
\begin{equation}
E_{ab} = \sum_{d} p(a \mid \theta_d)\, p(b \mid \theta_d),
\end{equation}

where $\theta_d$ are the unit's topic proportions and $p(a \mid \theta)$ is estimated from entity presence by topic. Under the null that $a$ and $b$ occur independently given topics, $c_{ab}$ is a sum of independent Bernoulli variables, and its exact Poisson-binomial upper tail gives a p-value. Benjamini--Hochberg (BH) at $q = 0.10$~\cite{src_fd901defbf} would then select edges, with FDR control guaranteed for independent p-values and under positive regression dependence~\cite{src_8e2dd93326}.

\textbf{Simulators.} All corpora were generated so that every pair is null, so the empirical FDR equals the probability of at least one rejection.

\textit{Known-topic study} (seed 778075, 400 independent corpora). Each corpus has 20 entities, all 190 pairs, and 96 training plus 96 test units whose topic $z_d$ alternates between two values. Entity $a$ is present in unit $d$ with probability $\pi_{z_d a}$, independently, where $\pi_{1\cdot}$ is a geometric grid from 0.035 to 0.55 and $\pi_{2\cdot}$ is the same grid reversed. The simulator then sets the presence probabilities of entities 2, 10 and 18 equal to those of entities 1, 9 and 17 in both topics; presence is still drawn independently for every entity, so no pair is associated. The plug-in null replaces $\pi$ by $(n_{ka} + 0.5)/(n_k + 1)$ estimated on the training units of topic $k$, the oracle uses the true $\pi$, and the conditional test conditions on the margins within each topic stratum, using the exact distribution of the sum of per-stratum hypergeometric counts.

\textit{Fitted-topic study} (seed 778076, 100 independent corpora per cell). Every corpus is generated from its own seed (778076 + 10,000 $\times$ cell + replicate), and the three LDA seed offsets refit the topic model to the same corpus. Topic mixtures are $\theta_d \sim \mathrm{Dirichlet}(0.3 \cdot \mathbf{1}_3)$ with three true topics. Each unit has 40 background words drawn from $\mathrm{Multinomial}(40, \theta_d^\top \beta)$, with topic--word distributions $\beta_k \sim \mathrm{Dirichlet}(0.15 \cdot \mathbf{1}_{60})$ over 60 words, and 12 entities present independently with probability $\theta_d^\top E_{\cdot a}$, where $E_{ka} \sim \mathrm{Uniform}(0.025, 0.45)$. Words and entities therefore share only the topic mixture and are otherwise independent. There are 384 training and 192 test units. The estimator fits batch variational LDA~\cite{src_3cec953488} to the training words only (entities excluded), with the correct (3) or wrong (2) number of topics, for 60 updates and three seed offsets (0, $10^6$, $2 \cdot 10^6$). It infers $\theta$ for test units with the fitted model and estimates each entity's topic profile by least squares of its presence on $\theta$, bounded to $[0, 1]$. The duplicate cell draws 96 training and 48 test units and repeats each four times. Real text is not modelled: words and entities share nothing beyond the topics, and there are no natural near-duplicates and no long-tailed entity frequencies.

\textbf{Results.} With known topics, BH on held-out plug-in null estimates reached an empirical FDR of 0.328 (Monte Carlo standard error 0.024), against 0.037 for the oracle null and 0.025 for a conditional test given the known topic strata. With fitted LDA, the correct number of topics gave 0.150 (95\% Wilson interval 0.09--0.23, which includes 0.10), and the wrong number gave 0.180--0.220 across seeds (intervals above 0.10). With duplicated units the rate was 0.950, and the oracle null also reached 0.890. That failure does not come from dependence among the pairwise tests: duplicated units violate the independent-unit Poisson-binomial null from which each p-value is computed, so even the true parameters give invalid p-values. The conditional test needs known, discrete topic strata, which inferred topic mixtures are not.

For the simulators tested, the estimated topic-conditioned test does not give reliable false-discovery control, so we do not use it to select edges. These simulators share only topic mixtures between words and entities and have no natural near-duplicates or long-tailed entity frequencies, so the results characterize these settings and do not establish calibration or miscalibration on real text. The remaining question was empirical: does the same score, used only as a ranking, improve retrieval? The retrieval results below show that it does not (\textminus{}0.16 [\textminus{}0.31, \textminus{}0.02] Recall@5 points).

\section{Dense-Seeded Entity Walks}\label{sec:methods}

Fig. 1 summarizes the method: an index built without a language model, and a walk seeded by a dense retriever.
\subsection{Entities and normalization}

spaCy 3.8.18 (https://spacy.io) with its en\_core\_web\_sm pipeline tags each passage's title and text. We drop DATE, TIME, PERCENT, MONEY, QUANTITY, ORDINAL and CARDINAL entities and normalize the rest by Unicode NFKC, case folding and whitespace collapsing, keeping strings of at least two characters. A passage mentions an entity at most once ($m_{ed} \in \{0, 1\}$).
\subsection{Graph and transitions}

Nodes are entities and passages. A passage moves to each of its entities with equal probability, and a passage with no entities keeps its probability (a self-loop). With \textbf{title anchoring}, an entity whose normalized string equals a passage's normalized title, or that title with its first parenthetical suffix removed (``Paris (band)'' becomes ``paris''), gains weight $w = 30$ towards that passage:
\begin{equation}
P_{e \to d} = \frac{m_{ed} + w\,[\mathrm{title}(d) = e]}{\sum_{d'} \bigl(m_{ed'} + w\,[\mathrm{title}(d') = e]\bigr)}.
\end{equation}

When several passages share a normalized title, every one of them receives the anchor weight. Table 1 gives the number of anchoring entities and collisions per corpus.

Optionally, entities also link to each other. Candidates are all co-occurring pairs ($c_{ab} \ge 1$), scored by raw count, by PMI $\log(c_{ab} N / (n_a n_b))$ with $N$ passages and $n_a$ passages mentioning $a$, or by the residual $\log((c_{ab} + 0.5)/(E_{ab} + 0.5))$. In the residual, $E_{ab}$ uses $p(a \mid \theta) = \sum_k \theta_k \phi_{ka}$ with $\phi_{ka} = \sum_d \theta_{dk} m_{da} / \sum_d \theta_{dk}$. $\theta$ comes either from LDA~\cite{src_3cec953488} (50 topics, 100 batch updates) or from a softmax of 20 times the cosine to 50 k-means centroids of the dense passage vectors. We keep the top fraction $f$ of pairs by score, that is the first $\lfloor fP \rfloor$ of $P$ candidate pairs after a stable sort by descending score (ties keep the enumeration order), with weight $\max(\text{score}, 0) + 10^{-6}$. Each kept pair becomes an undirected edge, entered in both directions with the same weight. An entity with kept edges sends a share $s$ of its probability along them, in proportion to their weights, and $1 - s$ to its passages. An entity without kept edges sends all of its probability to its passages. Table 2 lists the exact settings of every arm of the pre-registered test.
\subsection{Seeding and ranking}

BGE-base-en-v1.5~\cite{src_c48c5de4ba} (revision a5beb1e, official full-precision ONNX export, run with onnxruntime 1.32 and transformers 5.24 on CPU) encodes each passage as its title, a newline and its text, and each question prefixed by the query instruction ``Represent this sentence for searching relevant passages: ''. The [CLS] vector is L2-normalized, and inputs are truncated at 512 tokens. The three highest-scoring passages receive restart mass $0.9 \cdot \mathrm{softmax}((\cos_i - \cos_1)/\tau)$ with $\tau = 0.05$. The remaining 0.1 is split equally over question entities that exactly match graph entities, and it returns to the seed passages in the same proportions when no entity matches. With this restart vector $\mathbf{u}$, transition matrix $P$ and damping $\alpha = 0.7$, the visit probabilities solve
\begin{equation}
\mathbf{x} = (1-\alpha)\,\mathbf{u} + \alpha\, P^{\top}\mathbf{x},
\end{equation}

which 30 power iterations approximate, and passages are ranked by $\mathbf{x}$, as in PPR-based graph retrieval~\cite{src_8d5d5529d1,src_9697687359}. Seeds keep a large share of the probability, so the top of the list stays close to dense retrieval and the walk mainly decides which passages fill the next places. The method needs no LLM, training or relation extraction, unlike LLM-indexed graphs~\cite{src_8d5d5529d1,src_b656b3a169}.
\subsection{Baselines}

Dense retrieval ranks by cosine to the BGE-base query vector. BM25 lowercases and strips accents, removes English stop words and uses $k_1 = 1.2$, $b = 0.75$ and idf $\ln(1 + (N - n_t + 0.5)/(n_t + 0.5))$, with binary query terms. The hybrid fuses the dense and BM25 rankings over all passages by reciprocal rank with $k = 60$.
\subsection{Use of AI tools}

OpenAI Codex and Anthropic Claude Code (Claude Opus 5.5) were used to write and run experiment code and to draft the manuscript under the author's direction. All numbers come from executed code, and the author takes responsibility for the content.

\begin{table*}[t]
\centering
\caption{Held-out test corpora: graph size, title anchors and collisions, and CPU time of the walk (AMD EPYC 9354P, OpenMP thread setting 2; query encoding excluded). Shared title keys: normalized titles that more than one passage carries; every such passage receives the anchor weight.}\label{tab:1}
{\footnotesize\setlength{\tabcolsep}{4pt}\begin{adjustbox}{max width=\textwidth}
\begin{tabular}{lccccccc}
\toprule
\textbf{Corpus} & \textbf{Passages} & \textbf{Entities} & \textbf{\begin{tabular}[b]{@{}c@{}}Mention\\edges\end{tabular}} & \textbf{\begin{tabular}[b]{@{}c@{}}Entities\\naming a\\title\end{tabular}} & \textbf{\begin{tabular}[b]{@{}c@{}}Shared title\\keys\\(passages)\end{tabular}} & \textbf{\begin{tabular}[b]{@{}c@{}}Graph build\\(ms)\end{tabular}} & \textbf{\begin{tabular}[b]{@{}c@{}}Walk\\(ms/query)\end{tabular}} \\
\midrule
2WikiMultiHopQA & 6457 & 33180 & 54084 & 2878 & 78 (190) & 12 & 7.1 \\
HotpotQA & 9765 & 54481 & 92554 & 4620 & 98 (219) & 10 & 11.4 \\
MuSiQue & 11597 & 53461 & 95747 & 4100 & 376 (1571) & 9 & 12.2 \\
\bottomrule
\end{tabular}
\end{adjustbox}}
\end{table*}

\begin{table*}[t]
\centering
\caption{Arms of the pre-registered test, exactly as fixed in the analysis plan before any test outcome (SHA-256 digest given in the text; time-stamped hash record in the replication package). Walk arms: personalized PageRank, 30 iterations, seed passages from BGE-base cosine. Topic-residual edges use LDA with 50 topics and 100 batch updates (seed 2026) on word counts (English stop words removed, document frequency between 2 and 95\%, 20,000 most frequent words).}\label{tab:2}
{\footnotesize\setlength{\tabcolsep}{4pt}\begin{adjustbox}{max width=\textwidth}
\begin{tabular}{lcccccccc}
\toprule
\textbf{Arm} & \textbf{\begin{tabular}[b]{@{}c@{}}Seed\\passages k\end{tabular}} & \textbf{\begin{tabular}[b]{@{}c@{}}Temperature\\$\tau$\end{tabular}} & \textbf{\begin{tabular}[b]{@{}c@{}}Damping\\$\alpha$\end{tabular}} & \textbf{\begin{tabular}[b]{@{}c@{}}Title weight\\w\end{tabular}} & \textbf{\begin{tabular}[b]{@{}c@{}}Entity\\restart\\share\end{tabular}} & \textbf{\begin{tabular}[b]{@{}c@{}}Entity--entity\\edges\end{tabular}} & \textbf{Fraction f} & \textbf{Edge share s} \\
\midrule
Dense (BGE-base) & --- & --- & --- & --- & --- & --- & --- & --- \\
BM25 & --- & --- & --- & --- & --- & --- & --- & --- \\
Dense + BM25 (RRF, k = 60) & --- & --- & --- & --- & --- & --- & --- & --- \\
Walk, no title anchors & 3 & 0.05 & 0.7 & 0 & 0.1 & none & --- & --- \\
Walk with title anchors (primary) & 3 & 0.05 & 0.7 & 30 & 0.1 & none & --- & --- \\
 + count edges & 3 & 0.05 & 0.7 & 30 & 0.1 & raw counts & 0.05 & 0.2 \\
 + topic-residual edges & 3 & 0.05 & 0.7 & 30 & 0.1 & LDA residual & 0.05 & 0.2 \\
\bottomrule
\end{tabular}
\end{adjustbox}}
\end{table*}

\begin{figure*}[t]
\centering
\includegraphics[width=\textwidth]{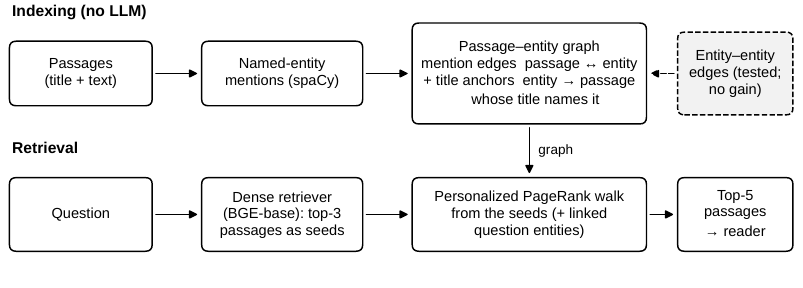}
\caption{Method overview. Indexing builds a passage--entity graph from named-entity mentions without a language model; title anchors link an entity to the passage whose title names it. Entity--entity edges (dashed) were tested and did not improve retrieval. At query time the top three dense passages seed a personalized PageRank walk, and the top five passages go to the reader}\label{fig:1}
\end{figure*}

\section{Evaluation Design}\label{sec:setup}
\subsection{Data}

Development used the 1,000-question HippoRAG releases of 2WikiMultiHopQA~\cite{src_9fc8cca664}, HotpotQA~\cite{src_3ef60f4b9e} and MuSiQue~\cite{src_b895a5852b}. They had already been used while the method was developed, so we keep them for development only. For testing, we drew 1,000 new questions from each official development split: 2WikiMultiHopQA dev, HotpotQA distractor dev and MuSiQue-Ans dev~\cite{src_9fc8cca664,src_3ef60f4b9e,src_b895a5852b}. The draw used a fixed seed and excluded every development question by identifier and normalized text. Following the HippoRAG construction, each test corpus is the union of all paragraphs of its sampled questions~\cite{src_8d5d5529d1}: 6,457, 9,765 and 11,597 passages. This makes the setting transductive: every passage belongs to some test question's context, which is smaller and denser in relevant evidence than open Wikipedia. Gold passages come from the supporting-fact titles or MuSiQue's supporting flags~\cite{src_3ef60f4b9e,src_b895a5852b}. In total the test set covers 3,000 records, one per question. Three questions (two in 2WikiMultiHopQA, one in HotpotQA) whose supporting title matched more than one paragraph are excluded from every retrieval metric, so 2,997 are scored for retrieval. Answer accuracy does not need gold passages, so it uses all 3,000.
\subsection{Protocol and statistics}

All configuration choices were made on the development subsets: seed count, temperature, damping, title weight, entity seeding and edge settings (development grids in the replication package). The test plan named the arms, the primary contrast and the decision rule. It was hashed together with the scoring code before any test outcome was computed, and the test was run once. The primary hypothesis was that the walk improves equal-weight macro Recall@5 over dense retrieval by at least 3 points with a 95\% bootstrap lower bound above zero. Secondary contrasts were set in advance: against the dense--BM25 hybrid, the walk without title anchors, and topic-residual edges against no edges and against count edges. Intervals are paired percentile bootstraps with 10,000 resamples: questions are resampled with replacement within each dataset, the per-dataset mean differences are averaged with equal weight in every resample, and per-dataset intervals use the same draws. These intervals are conditional on the constructed corpora, the fitted graphs, the retrieval configurations and the fixed predictions: they describe uncertainty from the sample of questions, not from re-sampling corpora, re-fitting topic models or re-running the walk. We report Recall@2, Recall@5 and All@5, the share of questions with every supporting passage in the top five. The LinearRAG comparison and answer accuracy were added after the pre-registered test and are reported as secondary analyses outside the pre-specified claims. The SHA-256 digest of the plan is 4db3b7f6113d0a2c 29fdbf6b0a7901d2 ec84efa590ccf957 2d16e9878c83174a (written in groups of 16 hexadecimal digits). The replication package contains the exact pre-registered plan and its hash record, time-stamped before the first test outcome, together with the test-sampling seed (20261202), source versions, the identifiers of all excluded development questions and an overlap audit. Pre-registration here means an internal freeze: the plan and code were hashed and time-stamped on our own system before the test was run, not filed with an external registry, so the record documents the order of our steps but is not an independent registration.

\textbf{Overlap between development and test.} No test question appears among the development questions. Passages do overlap, because each benchmark draws its questions from a shared pool of paragraphs: 12.5\% of 2WikiMultiHopQA test passages, 2.90\% of HotpotQA and 39.6\% of MuSiQue also occur in the corresponding development corpus, including 7.00\%, 3.10\% and 64.5\% of the test gold passages. Development tuning chose only six scalar settings and learned nothing passage-specific, and each corpus receives its own graph and topic model. The overlap is largest on MuSiQue, whose gain over dense retrieval (6.07 points) is smaller than on 2WikiMultiHopQA (20.02) but larger than on HotpotQA (4.15), so the overlap pattern neither explains the gains nor rules out a contribution from tuning. A post hoc check addresses part of this concern: on the 1,969 test questions none of whose gold passages occurs in the development corpus, the walk gains 13.10 points over dense retrieval (95\% CI [11.45, 14.76]) and title anchoring adds 3.76 points [2.99, 4.57], while topic-residual edges change Recall@5 by \textminus{}0.20 points [\textminus{}0.46, \textminus{}0.01]. On the other 1,028 questions the gain is 13.07 points [10.49, 15.61]. The gain therefore persists on questions whose gold passages were absent from development. The check removes only gold-passage overlap: it does not exclude shared non-gold passages, shared entities or adaptation of the six settings to corpus structure, and the subsets differ in composition across datasets, so it does not rule out a contribution from tuning.
\subsection{Answer accuracy}

Retrieval gains matter only if they help a reader~\cite{src_4fff969fd7}. Qwen2.5-7B-Instruct~\cite{src_6a543c9b88}, revision a09a354 (the repository's last commit, dated 12 January 2025, and therefore the one served when we downloaded it on 3 December 2026), runs in float16 with transformers on two T4 GPUs in Kaggle's default notebook image, whose library versions on that date were not recorded. The revision is inferred from the repository history at download time, not recorded at run time. It reads the top five passages from dense retrieval and from the full walk for every test question, in retrieval order. Prompts use the model's own chat template and are not truncated, as all of them fit well within its context length. The system prompt is ``You answer questions using only the given passages. Reply with the short answer only (an entity, name, date, number, or yes/no), with no explanation.'', and the user turn lists the passages as ``Title: \ldots{} text'' followed by the question. Decoding is greedy with at most 32 new tokens, and the first output line is the answer. We score exact match (EM) and token F1 after SQuAD-style answer normalization (lower case; punctuation and the articles a, an and the removed; whitespace collapsed), taking the best over the official answer and, for MuSiQue, its aliases~\cite{src_b895a5852b}. All generations are kept in the archive. The notebook rebuilds every test corpus from the official sources and checks it against the retrieval corpus by SHA-256 before any generation.
\subsection{Efficiency}

Indexing and retrieval for our method ran on an AMD EPYC 9354P server; the timing run set the OpenMP thread count to 2, and each timing was measured once. Indexing costs NER (46--98 s per corpus) and BGE-base encoding of all passages (9--20 min). ``Graph build'' times only the assembly of the transition matrix from the precomputed mention and anchor matrices (about 10 ms), not NER, encoding or loading. ``Walk'' times seeding and 30 power iterations for 1,000 queries from precomputed query--passage similarities, so it excludes query encoding; end-to-end retrieval adds one BGE-base encoding of the query. The walk took 7.1, 11.4 and 12.2 ms per query on the three corpora, excluding query encoding (Table 1).

\section{Retrieval on Held-Out Questions}\label{sec:results}

Table 3 gives the results on the held-out test set, and Fig. 2 summarizes them. Dense retrieval reaches macro Recall@5 of 70.3, and the walk reaches 80.4. The primary contrast is +10.08 points [9.23, 10.92], so the pre-specified decision rule is met. The gain holds on every dataset: +20.02 [18.46, 21.54] on 2WikiMultiHopQA, +4.15 [2.85, 5.51] on HotpotQA and +6.07 [4.57, 7.54] on MuSiQue. The walk improves Recall@2 by 3.38 points [2.80, 3.95]. It also raises the share of questions with every supporting passage in the top five, from 44.1\% to 80.3\% on 2WikiMultiHopQA and from 16.0\% to 27.9\% on MuSiQue. The dense--BM25 hybrid is slightly worse than dense alone, and the walk beats it by 10.75 points [9.78, 11.72].

The size of the gain follows how each benchmark was built. 2WikiMultiHopQA questions compose relations between Wikipedia entities, so the bridge passage is usually the page of an entity named in the first passage~\cite{src_9fc8cca664}. HotpotQA's dense baseline is already high (87.1), and many of its questions compare two entities that the question names~\cite{src_3ef60f4b9e}. MuSiQue's composed questions are the hardest for every method (Recall@5 51.4 dense, 57.4 with the walk)~\cite{src_b895a5852b}. MuSiQue also has the most title collisions (Table 1); we hypothesize, without having tested it, that collisions limit what anchoring can add there.
\subsection{Which components matter}

Table 4 gives the paired contrasts. Without title anchors, the walk still improves on dense retrieval by 5.81 points [5.05, 6.59]. Anchoring adds another 4.27 [3.76, 4.78]. Its share of the total gain, 42.4\%, is the incremental gain divided by the total gain for this ablation order (walk first, then anchors), not a unique decomposition of mechanisms. Its effect is largest on 2WikiMultiHopQA (+8.34 points, helping 224 questions and hurting 4) and smaller on HotpotQA (+2.75) and MuSiQue (+1.72). The replication package lists every development variant, which is exploratory and separate from the pre-registered test. On development data, the title weight helped most between 0 and 10 and changed little from 10 to 100. Entity specificity weighting, LDA- and embedding-residual mention weights and rank fusion of dense and walk scores changed macro Recall@5 by at most +0.12 points, and rank fusion lost up to 2.61 points. Seeding five passages instead of three lowered macro Recall@5 from 80.6 to 73.8; a plausible but untested explanation is that the seeds then occupy the top five places.
\subsection{Comparison with LinearRAG}

The closest pipeline precedent, SPRIG~\cite{src_42f97b956f}, was not run. LinearRAG is a published relation-free graph retriever with released code~\cite{src_f3d5b538a4}, and we evaluated it as the external comparator. After the pre-registered test we ran its released code (commit bcc94e6) on the same questions and corpora, recorded its top five passages and scored them exactly as above (Table 5). With its published per-dataset settings (all-mpnet-base-v2 encoder, transformer spaCy NER), it reaches Recall@5 of 83.0, 74.3 and 49.6 on 2WikiMultiHopQA, HotpotQA and MuSiQue, and the walk exceeds it by 11.44 points [10.31, 12.58]. With our BGE-base encoder and small spaCy model it reaches 73.6, 74.6 and 40.8, and the walk exceeds it by 17.40 points [16.22, 18.58], so the gap persists when the encoder and the NER model are matched jointly; this comparison does not separate the two. The matched run shares the models but not every input: LinearRAG encodes the bare question, without the retrieval instruction our method adds to BGE queries, and our harness indexed each passage as its position number, a colon, the title and the text. LinearRAG falls below dense retrieval on HotpotQA and MuSiQue in our runs. Its published settings for 2WikiMultiHopQA and HotpotQA weight dense similarity by 0.05 in passage scoring; one hypothesis, which we did not test, is that graph activation then outranks strong dense matches. These numbers come from our harness, not from the authors' results, which report answer accuracy. We did not re-tune LinearRAG, so the comparison shows its released configuration on these corpora, not its best attainable recall.
\subsection{Co-occurrence edges do not help}

On development data, no entity--entity edge type improved the anchored walk. We tried raw counts, PMI, LDA residuals and embedding-cluster residuals, each keeping a fraction $f$ of 0.05, 0.1 or 0.3 of candidate pairs with edge shares $s$ of 0.2 or 0.5. None of the 24 variants exceeded the walk without such edges (macro Recall@5 81.8; variants 81.0 to 81.8). On the pre-registered test, topic-residual edges change macro Recall@5 by \textminus{}0.16 [\textminus{}0.31, \textminus{}0.02] against no edges and by \textminus{}0.01 [\textminus{}0.12, 0.11] against count edges. The first interval excludes zero, but a change of less than a fifth of a point is negligible in practice. One explanation, not tested here, is that the walk already reaches a co-mentioned entity in two steps through any passage that mentions both, so a direct edge adds little new reachability; changes to the transition structure and to path lengths are competing explanations.

\begin{table*}[t]
\centering
\caption{Retrieval on 3,000 held-out test questions (1,000 per dataset; 998, 999 and 1,000 scored). Configuration pre-registered by hash before the single test run. R@k: supporting-passage recall at k; All@5: all supporting passages in the top five. Macro: equal-weight mean of Recall@5.}\label{tab:3}
{\footnotesize\setlength{\tabcolsep}{4pt}\begin{adjustbox}{max width=\textwidth}
\begin{tabular}{lcccc}
\toprule
\textbf{Method} & \textbf{\begin{tabular}[b]{@{}c@{}}2WikiMultiHopQA\\R@2 / R@5 /\\All@5\end{tabular}} & \textbf{\begin{tabular}[b]{@{}c@{}}HotpotQA R@2\\/ R@5 /\\All@5\end{tabular}} & \textbf{\begin{tabular}[b]{@{}c@{}}MuSiQue R@2\\/ R@5 /\\All@5\end{tabular}} & \textbf{Macro R@5} \\
\midrule
Dense (BGE-base) & 65.2 / 72.5 / 44.1 & 73.7 / 87.1 / 74.8 & 39.2 / 51.4 / 16.0 & 70.3 \\
BM25 & 56.1 / 66.3 / 34.1 & 54.9 / 71.7 / 47.8 & 34.2 / 44.3 / 9.1 & 60.8 \\
Dense + BM25 (RRF) & 62.0 / 71.7 / 42.0 & 65.8 / 85.3 / 71.2 & 39.3 / 52.0 / 16.5 & 69.7 \\
Walk, no title anchors & 67.1 / 84.2 / 62.5 & 74.2 / 88.5 / 78.6 & 40.7 / 55.7 / 25.1 & 76.1 \\
Walk with title anchors (ours) & 69.8 / 92.6 / 80.3 & 76.9 / 91.2 / 84.1 & 41.5 / 57.4 / 27.9 & 80.4 \\
 + count edges & 69.5 / 92.3 / 79.4 & 76.7 / 91.2 / 84.0 & 41.5 / 57.3 / 27.5 & 80.3 \\
 + topic-residual edges & 69.6 / 92.4 / 79.8 & 76.6 / 91.0 / 83.7 & 41.6 / 57.3 / 27.6 & 80.3 \\
\bottomrule
\end{tabular}
\end{adjustbox}}
\end{table*}

\begin{table*}[t]
\centering
\caption{Paired contrasts in Recall@5 points with 95\% paired query-bootstrap intervals (10,000 resamples), conditional on the constructed corpora, graphs and fixed predictions. Contrasts and decision rule were fixed in the pre-registered plan; wins/losses count questions.}\label{tab:4}
{\footnotesize\setlength{\tabcolsep}{4pt}\begin{adjustbox}{max width=\textwidth}
\begin{tabular}{lcccc}
\toprule
\textbf{Contrast} & \textbf{Macro} & \textbf{\begin{tabular}[b]{@{}c@{}}2WikiMultiHopQA\end{tabular}} & \textbf{HotpotQA} & \textbf{MuSiQue} \\
\midrule
ours $-$ dense & 10.08 [9.23, 10.92] & 20.02 [18.46, 21.54] (469/20) & 4.15 [2.85, 5.51] (135/52) & 6.07 [4.57, 7.54] (247/109) \\
ours $-$ dense+bm25 & 10.75 [9.78, 11.72] & 20.82 [19.24, 22.39] (480/22) & 5.96 [4.45, 7.46] (179/61) & 5.47 [3.62, 7.40] (283/177) \\
ours $-$ no anchors & 4.27 [3.76, 4.78] & 8.34 [7.29, 9.39] (224/4) & 2.75 [1.90, 3.60] (68/13) & 1.72 [0.98, 2.46] (65/20) \\
no anchors $-$ dense & 5.81 [5.05, 6.59] & 11.67 [10.30, 13.05] (313/26) & 1.40 [0.20, 2.65] (94/66) & 4.35 [2.99, 5.75] (205/110) \\
topic-residual edges $-$ ours & \textminus{}0.16 [\textminus{}0.31, \textminus{}0.02] & \textminus{}0.15 [\textminus{}0.40, 0.08] (5/8) & \textminus{}0.20 [\textminus{}0.50, 0.05] (2/6) & \textminus{}0.14 [\textminus{}0.40, 0.11] (5/8) \\
topic-residual edges $-$ count edges & \textminus{}0.01 [\textminus{}0.12, 0.11] & 0.13 [\textminus{}0.05, 0.33] (8/4) & \textminus{}0.15 [\textminus{}0.35, 0.00] (0/3) & 0.01 [\textminus{}0.19, 0.23] (4/5) \\
\bottomrule
\end{tabular}
\end{adjustbox}}
\end{table*}

\begin{table*}[t]
\centering
\caption{LinearRAG (released code, commit bcc94e6) on the same held-out test questions, scored like Table 3. Official: published per-dataset settings, all-mpnet-base-v2, en\_core\_web\_trf. Matched: BGE-base and en\_core\_web\_sm (same models; the inputs differ as described in the text). Last column: our walk minus LinearRAG, macro Recall@5 with 95\% paired-bootstrap interval. This comparison was added after the pre-registered test and uses LinearRAG's released settings without re-tuning, so the gap describes these configurations, not a LinearRAG tuned for these data.}\label{tab:5}
{\footnotesize\setlength{\tabcolsep}{4pt}\begin{adjustbox}{max width=\textwidth}
\begin{tabular}{lcccc}
\toprule
\textbf{Method} & \textbf{\begin{tabular}[b]{@{}c@{}}2WikiMultiHopQA\\R@2 / R@5 /\\All@5\end{tabular}} & \textbf{\begin{tabular}[b]{@{}c@{}}HotpotQA R@2\\/ R@5 /\\All@5\end{tabular}} & \textbf{\begin{tabular}[b]{@{}c@{}}MuSiQue R@2\\/ R@5 /\\All@5\end{tabular}} & \textbf{\begin{tabular}[b]{@{}c@{}}Ours minus\\method\\(macro R@5)\end{tabular}} \\
\midrule
LinearRAG (official settings) & 63.2 / 83.0 / 65.2 & 55.6 / 74.3 / 56.1 & 33.3 / 49.6 / 20.4 & 11.44 [10.31, 12.58] \\
LinearRAG (matched encoder and NER) & 56.1 / 73.6 / 53.3 & 55.5 / 74.6 / 56.2 & 27.6 / 40.8 / 13.0 & 17.40 [16.22, 18.58] \\
Walk with title anchors (ours) & 69.8 / 92.6 / 80.3 & 76.9 / 91.2 / 84.1 & 41.5 / 57.4 / 27.9 & --- \\
\bottomrule
\end{tabular}
\end{adjustbox}}
\end{table*}

\begin{figure*}[t]
\centering
\includegraphics[width=\textwidth]{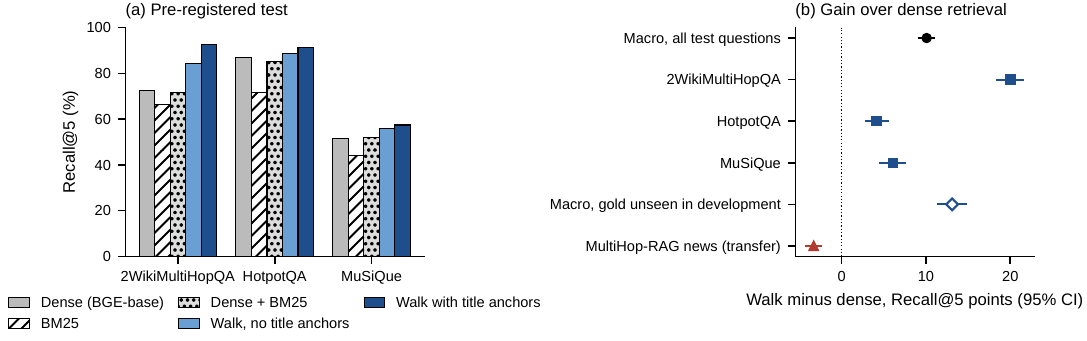}
\caption{Test results. (a) Recall@5 per dataset and method on the pre-registered test. (b) Recall@5 gain of the walk with title anchors over dense retrieval with 95\% paired-bootstrap intervals: macro and per dataset on the pre-registered test, macro on the 1,969 questions none of whose gold passages occurs in the development corpus (post hoc), and the pre-registered MultiHop-RAG news transfer test}\label{fig:2}
\end{figure*}

\section{Answer Accuracy}\label{sec:qa}

Table 6 reports end-to-end answer accuracy on all 3,000 test questions. With Qwen2.5-7B-Instruct reading the top five passages, macro EM rises from 34.2 to 40.6 (+6.40 [5.00, 7.70]) and macro F1 from 43.1 to 50.3 (+7.12 [5.75, 8.52]). Per dataset, EM rises from 38.3 to 47.7 on 2WikiMultiHopQA, from 49.4 to 54.4 on HotpotQA and from 14.8 to 19.6 on MuSiQue. The reader, prompt and decoding are identical across arms, so the difference comes from the retrieved passages alone. These intervals are paired query-bootstrap intervals with 4,000 resamples, computed after the run, and the answer-accuracy analysis was not part of the pre-registered plan.

\begin{table*}[t]
\centering
\caption{End-to-end answer accuracy with Qwen2.5-7B-Instruct reading the top five passages (greedy decoding, identical prompt), on all 1,000 questions per dataset (3,000), including the three excluded from retrieval scoring because answer scoring needs no gold passage. EM and token F1 against official answers (MuSiQue: plus aliases).}\label{tab:6}
{\footnotesize\setlength{\tabcolsep}{4pt}\begin{adjustbox}{max width=\textwidth}
\begin{tabular}{lcccccccc}
\toprule
\textbf{Retrieval} & \textbf{\begin{tabular}[b]{@{}c@{}}2WikiMultiHopQA\\EM\end{tabular}} & \textbf{\begin{tabular}[b]{@{}c@{}}2WikiMultiHopQA\\F1\end{tabular}} & \textbf{HotpotQA EM} & \textbf{HotpotQA F1} & \textbf{MuSiQue EM} & \textbf{MuSiQue F1} & \textbf{Macro EM} & \textbf{Macro F1} \\
\midrule
Dense (BGE-base) & 38.3 & 44.2 & 49.4 & 61.8 & 14.8 & 23.5 & 34.2 & 43.1 \\
Walk with title anchors (ours) & 47.7 & 54.8 & 54.4 & 67.0 & 19.6 & 28.9 & 40.6 & 50.3 \\
\bottomrule
\end{tabular}
\end{adjustbox}}
\end{table*}

\section{Transfer to News Articles}\label{sec:transfer}

The Wikipedia-derived benchmarks share one property that title anchoring depends on: passages are titled by the entities they describe. To test the walk where this does not hold, we ran a second pre-registered test on MultiHop-RAG~\cite{src_abbace2007}, a multi-hop benchmark built from news articles published in 2023. Its questions ask for comparisons between reports, inferences that combine facts from several articles, and temporal ordering of reported events, and they often name the outlets that published the evidence.

Corpus construction was fixed before any outcome. Each of the 609 articles was split at sentence boundaries into passages of about 180 words, with the headline as the passage title, giving 5,727 passages. For each evidence fact, the gold passage is the passage of its article that contains the fact, or the one with the largest word overlap (at least half of the fact's words) when it straddles a boundary. All 6,084 evidence facts were mapped. The 301 null queries, which have no evidence, were excluded, leaving 2,255 scored questions. The arms, the walk configuration and the decision rule are those of the main test, unchanged and untuned on this corpus; the plan and the unchanged method code were hashed before the run. The primary rule required the walk to exceed dense retrieval by at least 3 Recall@5 points with a 95\% bootstrap lower bound above zero.

Table 7 gives the results. The rule is not met: the walk reaches Recall@5 of 28.44 against 31.76 for dense retrieval, a change of \textminus{}3.32 points [\textminus{}4.19, \textminus{}2.44] (203 questions improved, 374 worsened), and it is lower on all three question types. Title anchors never change a ranking: one entity matches a headline, anchoring 12 passages of a single article, and the walks with and without anchors return identical lists. Entity--entity edges again make no difference (topic-residual edges \textminus{}0.09 points [\textminus{}0.28, 0.09]). BM25 is the strongest retriever at 44.98, ahead of the dense--BM25 hybrid at 43.02, and the walk minus the hybrid is \textminus{}14.58 points [\textminus{}15.73, \textminus{}13.45].

An exploratory follow-up, run after the pre-registered test and outside its claims, asked whether the walk adds anything to a lexical ranking. Only the choice of the three seed passages changed (from BM25, or from the dense--BM25 hybrid); the seed weights and all other settings are those of the main walk. Lexical seeds raise the walk to 39.96 (BM25 seeds) and 36.94 (hybrid seeds), but each walk still falls below the ranking it starts from: the BM25-seeded walk minus BM25 is \textminus{}5.01 points [\textminus{}5.81, \textminus{}4.23], and the hybrid-seeded walk minus the hybrid is \textminus{}6.08 points [\textminus{}6.93, \textminus{}5.21], again lower on every question type. On this corpus, moving through shared entity mentions leads away from the passages that answer the question, whatever the starting ranking. A plausible explanation, which we did not test, is that news entities (companies, people, outlets) recur across many articles, so the walk spreads probability over loosely related reports, whereas on Wikipedia a mention leads to the single page about the entity.

\begin{table*}[t]
\centering
\caption{MultiHop-RAG news transfer test: 2,255 questions with evidence over 5,727 passages with headlines as titles. The first seven rows are the arms of the pre-registered test, configured exactly as in Table 2 and not tuned on this corpus; the last two are exploratory runs made afterwards, in which only the seed passages come from BM25 or the dense--BM25 hybrid. Recall@5 by question type: comparison (856), inference (816) and temporal (583). Differences quoted in the text are computed from unrounded values.}\label{tab:7}
{\footnotesize\setlength{\tabcolsep}{4pt}\begin{adjustbox}{max width=\textwidth}
\begin{tabular}{lcccccc}
\toprule
\textbf{Method} & \textbf{R@2} & \textbf{R@5} & \textbf{All@5} & \textbf{\begin{tabular}[b]{@{}c@{}}R@5\\comparison\end{tabular}} & \textbf{\begin{tabular}[b]{@{}c@{}}R@5\\inference\end{tabular}} & \textbf{R@5 temporal} \\
\midrule
Dense (BGE-base) & 18.2 & 31.8 & 8.3 & 39.6 & 23.9 & 31.2 \\
BM25 & 30.0 & 45.0 & 17.5 & 54.7 & 38.2 & 40.2 \\
Dense + BM25 (RRF) & 26.0 & 43.0 & 14.2 & 52.6 & 35.1 & 40.2 \\
Walk, no title anchors & 18.0 & 28.4 & 5.7 & 36.0 & 21.6 & 26.8 \\
Walk with title anchors (pre-registered primary) & 18.0 & 28.4 & 5.7 & 36.0 & 21.6 & 26.8 \\
 + count edges & 18.0 & 28.4 & 5.9 & 36.0 & 21.5 & 26.8 \\
 + topic-residual edges & 18.0 & 28.3 & 5.7 & 36.1 & 21.6 & 26.5 \\
Exploratory: walk seeded from BM25 & 28.0 & 40.0 & 11.2 & 48.6 & 32.8 & 37.3 \\
Exploratory: walk seeded from dense + BM25 & 22.8 & 36.9 & 9.4 & 44.6 & 29.9 & 35.5 \\
\bottomrule
\end{tabular}
\end{adjustbox}}
\end{table*}

\section{Discussion}\label{sec:discussion}

On the three Wikipedia-derived benchmarks tested, the results point to a simple account of LLM-free entity graphs. Their value appears to come from moving between passages through the entities they mention. That move works best when a mention leads to the passage about the entity, as the anchoring gain of 4.27 points shows. Title anchoring recovers part of what Wikipedia hyperlinks gave earlier multi-hop retrievers~\cite{src_b0b8ddcd1c,src_381c2c9bac}, without a verified link. The pairwise entity statistics we tested, whether raw, PMI-normalized or conditioned on topics, added no benefit to a walk that already connects co-mentioned entities through shared passages. Designs that invest in co-occurrence neighbourhoods~\cite{src_42f97b956f,src_8a388fb262} may gain more from better mention-to-passage anchoring where passages carry entity titles.

The calibration results add a caution. In our synthetic nulls, plug-in estimates, a misspecified number of topics and duplicated units broke false-discovery control (empirical FDR 0.180--0.950 at a nominal 0.10), while the correctly specified fitted-LDA case was inconclusive. Real corpora also contain near-duplicates and estimated topics, but we did not measure calibration on real text. Since the ranking benefit was also absent on the tested corpora, we do not recommend topic-conditioned edge selection for retrieval graphs on the evidence available.

The news transfer test sets the boundary of this account. Where passages are not titled by entities, anchoring has nothing to attach to, and the remaining walk over shared mentions hurt retrieval from dense, BM25 and hybrid starting points alike. LLM-free entity walks are therefore not a general-purpose addition to lexical or dense retrieval; we hypothesize that their value on these benchmarks comes from the entity-page structure of Wikipedia, but one news corpus differs from Wikipedia in many other ways, so this attribution is not established.

Absolute numbers should be read with care. Our encoder is BGE-base, about 110M parameters~\cite{src_c48c5de4ba}. Published HippoRAG 2 recall uses a 7B embedder and LLM-built graphs on the HippoRAG release subsets, so it is not a matched comparison~\cite{src_9697687359}. The relevant comparison here is the paired gain over the same dense retriever on identical held-out questions.

\section{Limitations}\label{sec:limitations}

Title anchoring assumes that passages are titled by the entities they describe, as in Wikipedia-derived corpora~\cite{src_3ef60f4b9e,src_9fc8cca664}. On one corpus without such titles, MultiHop-RAG news, the pre-registered walk changed Recall@5 by \textminus{}3.32 points relative to dense retrieval and was well below BM25, so the gains reported here should not be expected outside entity-titled corpora; we tested one such corpus, with our own passage segmentation and gold mapping. On the Wikipedia benchmarks the walk without anchors still gained 5.81 points over dense retrieval, but on news it did not. Exact title matching also anchors every passage that shares a normalized title, and MuSiQue has 376 such shared titles. The test corpora are transductive unions of each question's paragraphs, not open Wikipedia~\cite{src_8d5d5529d1}. Development and test sets come from the same three benchmark families: the test questions are new, but corpus style and question templates are shared~\cite{src_9fc8cca664,src_b895a5852b}. Hyperparameters were tuned for macro Recall@5 on the development subsets, and the method is sensitive to the number of seed passages. LinearRAG was run from its released code with published and matched settings but was not re-tuned~\cite{src_f3d5b538a4}. We did not re-run LLM-indexed systems, SPRIG, ContextRAG, SAG2, hopscope or HopGraph under a matched budget~\cite{src_42f97b956f,src_647a26e5a7}. Answer accuracy uses one 7B reader with a single prompt; its model revision was inferred from the repository history rather than recorded at run time, and the notebook image's library versions were not recorded. The plan's digest is printed in the text, but the plan itself and its time-stamped hash record can be audited only from the replication package. Efficiency was measured on one CPU server. The calibration study uses small synthetic corpora with a simplified entity layer and does not establish calibration or miscalibration on real text~\cite{src_3cec953488}.

\section{Conclusion}\label{sec:conclusion}

A dense-seeded walk over a passage--entity graph, with mentions anchored to the passages they name, improves multi-hop retrieval by about ten Recall@5 points over a dense retriever on 3,000 held-out questions, and, in a comparison added after the pre-registered test, it exceeds LinearRAG run on the same questions, with no LLM in the loop. In our ablation order, adding title anchors contributed 42.4\% of the total gain. Topic-conditioned co-occurrence, the signal this study set out to calibrate, was not a reliable test statistic in the simplified simulators tested and did not help as an edge weight on these benchmarks. On these Wikipedia-derived benchmarks, title anchors helped and the entity--entity edges we tested did not; on news articles without entity titles, a pre-registered transfer test found that the walk lowers recall below dense retrieval, and exploratory runs found it below BM25 and the hybrid as well. LLM-free entity walks help where passages are titled by the entities they describe, and the evidence here does not support them elsewhere.

\section*{Declarations}

\textbf{Competing Interests.} The author has no relevant financial or non-financial interests to disclose.

\textbf{Funding Information.} No funding was received for conducting this study.

\textbf{Author contribution.} Yawar Azad conceived and designed the study, implemented and ran the experiments, analysed the results and wrote the manuscript.

\textbf{Data Availability Statement.} The benchmarks are not redistributed; they are used under their original terms: HotpotQA, 2WikiMultiHopQA, MuSiQue, the HippoRAG release and MultiHop-RAG. The replication package is deposited at Zenodo (\url{https://doi.org/10.5281/zenodo.25393005}) and contains the study code; both pre-registered plans with their SHA-256 hash records; the test-set construction, the identifiers of the excluded development questions and a manifest of the source files with their SHA-256 digests; passage keys of every development and test corpus, from which the overlap audit and the post hoc overlap check can be replayed; the development grids; per-query top-five lists for every arm, including the raw LinearRAG lists, and the LinearRAG harness; the answer-accuracy notebook with its input builder and the exact bootstrap used for its intervals; the MultiHop-RAG passage construction and gold mapping and the exploratory seeding script; and the calibration code with its plans, freeze records and per-replicate results. The per-corpus synthetic arrays of the fitted-topic study (about 190 MB) are regenerated from their seeds by that code. The answer-accuracy and LinearRAG notebooks rebuild the test corpora from the official sources and check them by hash.

\textbf{Research Involving Human and/or Animals.} Not applicable: the study uses public benchmark datasets and involves no human participants or animals.

\textbf{Informed Consent.} Not applicable.

\bibliography{refs}

\end{document}